\documentclass[12pt]{article}

\usepackage[margin=2.5cm]{geometry}
\usepackage{amsmath}
\usepackage{booktabs}
\usepackage{longtable}
\usepackage{graphicx}
\usepackage{multirow}
\usepackage{array}
\usepackage[font=small,labelfont=bf,skip=6pt,justification=justified]{caption}
\usepackage{enumitem}
\usepackage[hidelinks]{hyperref}
\usepackage{microtype}
\usepackage{pdflscape}
\usepackage{setspace}

\usepackage[T1]{fontenc}
\usepackage{mathptmx}          

\setlist[itemize]{leftmargin=1.4em,itemsep=2pt,topsep=3pt}
\setlist[enumerate]{leftmargin=1.6em,itemsep=2pt,topsep=3pt}
\renewcommand{\tablename}{Table}
\begin{document}
\begin{center}
\singlespacing
\textbf{\Large Domain Adaptation in Intraoperative Hypoxemia Prediction Across Institutions and Populations}\\[14pt]
Eugene Kim\textsuperscript{1,$\dag$}, Hyeryun Park\textsuperscript{2,$\dag$},
Dongeun Kang\textsuperscript{3,$\dag$},
Boohwi Hong\textsuperscript{4}, Dongheon Lee\textsuperscript{5},
Kichang Lee\textsuperscript{6}, Hyeonhoon Lee\textsuperscript{7},
Quanzheng Li\textsuperscript{3},  Hyungchul Lee\textsuperscript{2,8$*$},
Kyungsang Kim\textsuperscript{3,$*$}\\[10pt]
\small
\textsuperscript{1}Department of Anesthesia, Critical Care and Pain Medicine, Massachusetts General Hospital and Harvard Medical School, Boston, MA 02114, USA\\
\textsuperscript{2}Healthcare AI Research Institute, Seoul National University Hospital, Seoul, 03122, Republic of Korea\\
\textsuperscript{3}Department of Radiology, Massachusetts General Hospital and Harvard Medical School, Boston, MA 02114, USA\\
\textsuperscript{4}Department of Anesthesiology and Pain Medicine, Chungnam National University Hospital, Daejeon, Republic of Korea\\
\textsuperscript{5}Department of Radiology, Seoul National University College of Medicine, Seoul National University Hospital, Seoul, Republic of Korea\\
\textsuperscript{6}Department of Cardiology, Massachusetts General Hospital and Harvard Medical School, Boston, MA 02114, USA\\[6pt]
\textsuperscript{7}Department of Transdisciplinary Medicine, Seoul National University Hospital, Seoul, Republic of Korea\\[6pt]
\textsuperscript{8}Department of Anesthesiology and Pain Medicine, Seoul National University College of Medicine and
Seoul National University Hospital, Seoul, Republic of Korea\\[6pt]

\textsuperscript{$\dag$}These authors contributed equally to this work.\\
\textsuperscript{$*$}Corresponding author: kkim24@mgh.harvard.edu
\end{center}

\begin{abstract}
\noindent
Intraoperative hypoxemia is common in pediatric anesthesia and,
without prompt intervention, can progress to cardiac arrest. Prediction models
are usually developed in one institution and one patient population, so they
perform less well in another hospital, where patient composition, care
environment and labeling conventions differ. Even when the data format is
identical, a model trained elsewhere cannot be used as it stands, and the
number of local labels and the method needed to adapt it are unknown. We
analyzed two cohorts with the same data format: a pediatric surgical cohort at
Seoul National University Hospital (SNUH) and a mixed adult intensive-care and
operating-room cohort at Massachusetts General Hospital (MGH) covering the
whole of 2025. Models pre-trained on SNUH were applied to MGH without
retraining, and adapters trained on 100--1,000 MGH local labels were compared
under three input representations on a single fixed 8,061-event evaluation set,
with five replicate training sets and five model seeds each. The area under
the receiver operating characteristic curve (AUROC) fell from a mean of 0.9679
to 0.7539. Training on all 32,245 MGH events reached 0.8890, and the adapter
trained on 1,000 local labels reached 0.8819, about 99\,\% of that reference
(96--98\,\% with 300 labels): the performance of a model trained on tens of
thousands of events was reproduced with hundreds to 1,000 labels. Changing the
raw-signal representation to the derived-plus-pre-trained one gained up to
$+0.0420$ AUROC at all five label counts, and appending the frozen predictions
to the raw signals gained up to $+0.0137$. The adapter was calibrated on the
destination cohort (expected calibration error 0.042 vs 0.176 for the frozen
model). A model pre-trained elsewhere can therefore be adapted with a small
set of local labels and a destination-specific input representation.
\end{abstract}

\vspace{-0.6em}
\noindent\textbf{Keywords:} intraoperative hypoxemia; institutional domain shift;
adaptive application; label efficiency; representation engineering; ventilator
signals; critical care

\vspace{0.6em}
\noindent\textbf{Abbreviations:} AUROC, area under the receiver operating
characteristic curve; AUPRC, area under the precision--recall curve; CV,
cross-validation; EtCO$_2$, end-tidal carbon dioxide; FiO$_2$, inspired oxygen
fraction; ICU, intensive care unit; MGH, Massachusetts General Hospital; MV,
minute ventilation; PIP, peak inspiratory pressure; SD, standard deviation;
SNUH, Seoul National University Hospital; SpO$_2$, blood oxygen saturation;
TV, tidal volume

\vspace{0.8em}
\noindent\textbf{Data Availability Statement:} The SNUH source data are
publicly available as an open dataset
(\url{https://maic.or.kr/challenge/21/info/overview}). The MGH source data are
not publicly available; this study is performed under institutional review board
approval (IRB\# 2026P001821), and the two institutions did not share data with
each other.
All codes used in this study with the frozen pre-trained models and all analysis outputs are available from the corresponding author on
reasonable request.

\section{Introduction}
\label{sec:intro}

Intraoperative hypoxemia is a common complication in pediatric general
anesthesia, and when desaturation does not recover it may lead to loss of
consciousness and cardiac arrest and to emergency ventilatory assistance
\cite{Mir2015,Harless2014}. Children have a smaller functional residual capacity
and a smaller oxygen store than adults, so arterial oxygen saturation falls
rapidly once oxygen supply is interrupted. In clinical cohorts, the incidence of
intraoperative hypoxemia during pediatric surgery has been reported to be
approximately 12 \% \cite{deGraaff2013}. It therefore remains an important
clinical task for the anesthesiologist to interpret the monitoring waveform in real
time, so that intervention is possible before the event occurs.

In response to this need, a number of machine-learning models have been
developed that take intraoperative mechanical ventilation monitoring signals as
input and output the probability of hypoxemia one minute later
\cite{Park2023,Erion2017,Liu2022}. These models operate on signals that are
already recorded, without the attachment of additional sensors or the
application of any treatment. Lundberg and colleagues reported a system that
predicts intraoperative hypoxemia in advance and permits intervention, using an
explainable machine-learning model \cite{Lundberg2018}, and Park and colleagues
predicted pediatric hypoxemia from high-resolution signals at 2-second
intervals \cite{Park2023}. Hypoxemia prediction has since been extended to
intraoperative hypoxemia \cite{Shin2023}, pediatric bronchoscopy
\cite{Chi2026,LiX2025}, pediatric dental sedation \cite{ChenJS2026}, sedation
colonoscopy \cite{Lu2024,Fang2023}, multicenter prospective endoscopic sedation
\cite{LiN2026}, multimodal prediction combining imaging, pulmonary function and
blood gas \cite{Huang2025}, and postoperative hypoxemia in elderly patients
\cite{Sha2026}, so that the range of application has widened, and a systematic
review of the relevant literature has also been published
\cite{Pigat2024,Mohammadi2026}. The reported discrimination performance is at
the level of an AUROC of 0.85--0.94 by internal validation, depending on the
dataset and the model. This direction of development has also been supported by
the dissemination of monitoring data standardisation tools that make it
possible to record and reuse high-resolution synchronised signals freely across
multiple anesthetic devices \cite{Lee2018}.

Most of these models, however, are developed in a single patient population at a
single institution, and are therefore difficult to apply unchanged to another
institution. When the institution changes, the patient composition (age,
ethnicity, baseline comorbidities), the clinical environment, the monitoring
devices and the labeling convention for hypoxemia all change together. Even
when the same data format is recorded, the patterns learned at one institution
are not directly valid on the data of another institution, and cases in which
the performance of the applied model differs greatly between institutions have
been reported repeatedly \cite{Zech2018}. A case of sepsis prediction in which
the AUROC collapsed to 0.63 in multi-institution external validation has also
been reported \cite{Tranchellini2026}, and in the same study fine-tuning was
always inferior, whereas retraining, pooling and domain adaptation were
superior depending on the sample size. In a systematic review that analyzed
1,072 clinical prediction models, only 9.9 \% of the studies performed external
validation and only 5.2 \% reached actual clinical application \cite{Suh2026}.
In an analysis targeting oncology prediction models, the external validation
rate was 31 \% \cite{Whittle2026}. There are attempts to typify the causes of
performance degradation, and analyses that attribute it to changes in spectrum
and prevalence \cite{VanCalster2026,Poterucha2026,Tohyama2025}, but no study
was identified within the scope of our search that quantified the degradation
and separately quantified how much of it is recoverable.

This problem arises not only when the institution differs, but also when the
patient population differs. When a model developed in pediatric surgical
patients is to be applied to a mixed cohort of adult operating-room and
intensive-care patients, even when the two cohorts record the same monitoring
signals in the same format, it is necessary to know whether the patterns that
the model has learned are valid at the destination, and if so to what extent,
and what must be supplemented by destination labels. The transfer-learning
literature reports results obtained after fine-tuning at the destination, but
does not compare those results with the upper bound of performance that the
destination cohort itself supports \cite{Mutnuri2024,Babel2025,Xie2026}.

The existing literature treats the number of destination labels that have to be
acquired and the input representation with which they are used as two separate
questions. The external validation literature for peri-operative models
reports the size of the performance loss on transfer, but does not address
whether that loss is recoverable. The few-label learning literature describes
how performance changes with the number of labels for a fixed input
representation, but does not treat the representation as an independent factor
\cite{Snell2017,Riley2019,Riley2024P3}. The instability of the AUROC itself
after transfer has also been quantified. In an analysis of 469 models and
1,603 external validations, the heterogeneity of the AUROC was 0.055, and the
prediction interval in a new environment was at least $\pm0.1$
\cite{vanLeeuwen2025}. In other words, the statement that the AUROC fell by
0.05 after transfer can differ by that much depending on the institution and
the sample.

Whether the design of the input representation governs performance is also the
subject of conflicting results. In a comparison in which the same network
received raw signals and engineered representations as input respectively, the
engineered representation was superior \cite{Mamandipoor2026}, and there are
also results in which the performance of handcrafted features and of deep
learning was equivalent while the interpretability of the handcrafted features
was superior \cite{Kolliyil2025}. There are also reports that the performance of
raw waveforms and of summary statistics was equivalent \cite{Isaksen2025,Shim2025}.
In contrast, an opposite conclusion was reported for the task of predicting
intraoperative hypotension: in 320,000 surgical cases, a transformer that
learned raw dynamic time series was superior to XGBoost in recall and in
calibration \cite{Zhu2026}. This discrepancy is most likely a consequence of the
confounding of representation and model family. In other words, models that
learn the representation themselves from large data and tree models that use
explicit derived features in small samples were compared under different
conditions. The value of a representation should therefore be treated as a
proposition that depends on the number of labels and on the model family.

One related technique is to use the predictions of a frozen model as features
of a downstream model. The closest example is a study that combined
institution-specific models from 23 hospitals by federated stacking and
outperformed single-institution models \cite{Cao2026}, and a study that adapted
a frozen model to a new hospital without retraining \cite{Jeong2026}. These
approaches, however, require infrastructure for sharing predictions between
institutions.

For a hospital that intends to introduce a hypoxemia prediction model trained at
another institution, the practical question is what is required to apply that
model at the destination institution: first, how many destination labels must
be secured, and second, with which input representation those labels should be
used. This study addresses the gap above using two cohorts that differ in both
institution and patient population but share the same data format, namely the
pediatric surgical cohort of Seoul National University Hospital (SNUH) and the
mixed adult operating-room and intensive-care cohort of Massachusetts General
Hospital (MGH). The purpose of this study is not to perform an external
validation, but to quantify the procedure for adapting a model trained at
another institution to the data characteristics of the destination institution,
and the minimum local resources that this procedure requires. We will address the followings:

\begin{enumerate}
\item To quantify the degradation in AUROC when a hypoxemia prediction model
pre-trained at SNUH is transferred to MGH without retraining, and to quantify
the range that is recovered with local labels, taking training on the whole
destination as the reference baseline.
\item To quantify how closely an adapter trained on N MGH local labels
approaches the upper bound reached by training on the whole of MGH, and how
much the result varies with the choice of the local training sample.
\item To compare three input representations, namely raw signals, handcrafted
derived features and summary probabilities from frozen models, as a factor
independent of the number of labels, and thereby to establish whether the
patterns learned by the pre-trained model can be reused at a destination that
differs in both institution and patient population.
\end{enumerate}

\section{Materials and Methods}
\label{sec:methods}

\subsection{Study design}
\label{sec:design}

The study is a retrospective cohort study that uses two cohorts with identical
data formats but different institutions and different patient populations.
Three hypoxemia prediction models are pre-trained on the SNUH pediatric
surgical cohort and are transferred, without any re-training, to the mixed
adult operating-room and intensive-care cohort of MGH, where the resulting loss
of performance is measured. A small adapter trained only on MGH local labels
is then used to quantify, through a comparison of three input representations,
how much of that loss it recovers.

Both cohorts record the same six monitoring signals at 2-second intervals over
30 time points and therefore share the same data format. The question of the
present study is how patterns learned in one patient population at one
institution can be used in a different patient population at another
institution when the data format is the same, and what local resources are
required to do so. The study does not perform an external validation; it
quantifies the procedure for adapting a model learned at another institution
to the destination institution, and the minimum number of local labels that
procedure requires.

The number of local labels ($N$) is defined as a learning-curve design that
describes how performance recovers as the number of labels available for
adaptation increases. $N=100$ is the left end of the curve, the region of
large sample variability, and is used to read off the point at which the
curve converges towards the upper bound of the destination cohort. Performance
at any single value of $N$ is therefore not presented as a clinical
recommendation.

\begin{figure}[htbp]
\centering
\includegraphics[width=0.86\textwidth]{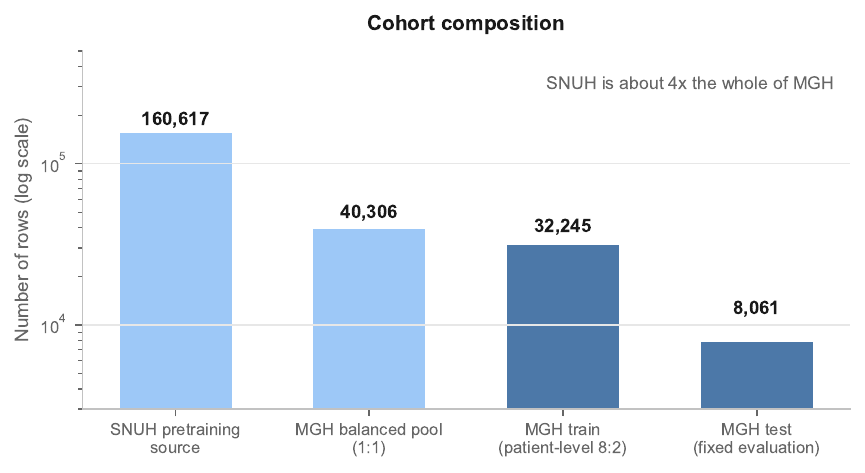}
\caption{Cohort composition. The SNUH pre-training source is about four times
larger than the whole of MGH; the MGH pool was balanced 1:1 before a
patient-level 8:2 split.}
\label{fig:cohorts}
\end{figure}

The experiments are organized in three tiers. The composition of the two
cohorts and the sizes of the training and evaluation sets are summarized in
Fig~\ref{fig:cohorts}.

\begin{enumerate}
\item \textbf{Pre-training.} Training data: the SNUH training block of
128,493 events; evaluation set: the SNUH hold-out of 32,124 events; role:
internal validation baseline, measurement of the transfer performance to MGH,
and generation of pre-trained features.
\item \textbf{Upper bound.} Training data: all 32,245 events of the MGH
training pool; evaluation set: the MGH evaluation set of 8,061 events; role:
the upper bound of performance that the destination cohort supports.
\item \textbf{Adapters.} Training data: $N$ events $\times$ 5 replicates drawn
from the MGH training pool; evaluation set: the MGH evaluation set of 8,061
events; role: performance by representation and reach relative to the upper
bound.
\end{enumerate}

Hyperparameter tuning is an active research topic but not a general practice
for clinical prediction models, and the constraints are tighter still in
settings where data cannot be shared across institutions: the training
material itself is limited, so both the cost of a search and the risk that the
search itself overfits are larger. The present study therefore used one fixed
set of hyperparameters for every condition and measured directly, in a separate
control experiment, how much performance a search would have added
(Section~\ref{sec:adapters}).

Hereafter an ``event'' denotes the analysis unit corresponding to one 60-second
observation window.

\subsection{Data sources and ethics}

The SNUH cohort is a dataset of monitoring signals recorded at 2-second
intervals during mechanical ventilation under general anesthesia in children.
The MGH cohort is a dataset of adult patient monitoring data recorded in the
intensive care unit and in the operating room over one year, from 2025-01-01
to 2025-12-31, with the same six signals recorded at 2-second intervals. The
two cohorts differ in country, institution, patient population, care
environment, monitoring equipment and labeling protocol. The MGH cohort
comprises 45,302 patients in total, including the cases labeled as
hypoxemia, of whom 26,610 (58.7\,\%) were used in the final analysis
(Section~\ref{sec:mgh}).

In the MGH cohort, a hypoxemia event was detected when SpO$_2$ fell to
93\,\% or below and remained there for at least 10 seconds; for each detected
event, the data from two minutes before to one minute before the time point at
which SpO$_2$ first reached 93\,\% were collected.

Both cohorts are de-identified retrospective data obtained under the
institutional review board approval of the respective institution, with the
requirement for individual consent for the collection and use of personal data
waived. The SNUH cohort is an open dataset
(\url{https://maic.or.kr/challenge/21/info/overview}), and the MGH cohort was
provided under institutional review board approval (IRB\# 2026P001821). The
two institutions did not share data with each other, so no data use agreement
was required. The present analyses were performed on the de-identified derived
datasets only.

\subsection{Input signals and preprocessing}
\label{sec:signals}

The input comprises six signals sampled at 2-second intervals over 30
consecutive time points, that is, a 60-second observation window
(Table~\ref{tab:signals}).

\begin{table}[htbp]
\centering
\small
\begin{tabular}{@{}lllp{5.4cm}@{}}
\toprule
Signal & Meaning & Unit & Slot mapping (source column) \\
\midrule
\texttt{spo2} & Blood oxygen saturation & \% & \texttt{SpO2\_s00 $\dots$ SpO2\_s29} \\
\texttt{etco2} & End-tidal carbon dioxide & mmHg & \texttt{EtCO2\_s00 $\dots$ EtCO2\_s29} \\
\texttt{fio2} & Inspired oxygen fraction & \% & \texttt{FiO2\_s00 $\dots$ FiO2\_s29} \\
\texttt{tv} & Tidal volume & mL & \texttt{TV\_s00 $\dots$ TV\_s29} \\
\texttt{pip} & Peak inspiratory pressure & cmH$_2$O & \texttt{PIP\_s00 $\dots$ PIP\_s29} \\
\texttt{mv} & Minute ventilation & L/min & \texttt{MV\_s00 $\dots$ MV\_s29} \\
\bottomrule
\end{tabular}
\caption{The six intraoperative signals and their mapping into the 180-slot
vector. The mapping is one to one and in order, and no unit conversion is
applied.}
\label{tab:signals}
\end{table}

The data schema comprises 181 columns, that is, 180 signal slots and the
label in the last column. The slots are arranged in slot-major order,
\texttt{spo2\_0, etco2\_0, fio2\_0, tv\_0, pip\_0, mv\_0, spo2\_1,
$\dots$, mv\_1, $\dots$, spo2\_29, $\dots$, mv\_29}; the index of the
180-dimensional vector is time point $\times 6+$ signal number. This
ordering is identical to the input order of the frozen SNUH models, which is
a prerequisite for passing the pre-trained models over the MGH events unchanged.

Preprocessing consisted of three steps. First, binary strings were normalized
to 0/1. Second, events with missing values were removed and each column was
coerced to a numeric type, after which the events that failed the conversion
and the remaining missing values were removed again. Third, no feature scaling
was applied: random forest, XGBoost and TabNet were all trained on the
original scale. After preprocessing, 0 events were removed and 0 missing values
were present in both the 160,617 SNUH events and the 40,306 MGH events.

\subsection{Prediction target}

The prediction target is the binary label \texttt{hypoxemia} of a hypoxemia
event occurring within one minute after the 60-second observation window. The
event definition reflects the labeling protocol of each institution, and the
fact that the strength of the label signal is not the same at the two
institutions is described in the results.

\subsection{Pre-training on the SNUH cohort}
\label{sec:snuh}

The SNUH data comprise 160,617 events $\times$ 181 columns, with 107,078
negative and 53,539 positive labels (positivity 0.3333). The source data were
pre-balanced in a negative:positive ratio of 2:1. No class weighting and no
resampling were applied for the class imbalance.

The data were split 8:2 by stratified extraction (seed 42) into a
training block of 128,493 events (85,662 negative, 42,831 positive) and a
hold-out block of 32,124 events (21,416 negative, 10,708 positive).

Pre-training used three models, random forest \cite{Breiman2001}, XGBoost
\cite{Chen2016} and TabNet \cite{Arik2021}. For each model, a fixed list of
candidate settings was evaluated exhaustively; no grid, random or Bayesian
search was performed. Ten candidate settings were defined per model.
The internal cross-validation was a 5-fold stratified cross-validation
performed inside the training block only (seed 42), and the cross-validation
measure was the mean of the five fold AUROCs. The final model was retrained
on the whole training block with the selected setting; since all three models
use early stopping, the training block was divided into 115,643 events (90\,\%)
and 12,850 events (10\,\%), the latter being reserved for the early-stopping
internal validation and not used as an evaluation set. The early-stopping
floor allowed all three models to stop only after at least 30 epochs. The evaluation measures were the hold-out
AUROC and the hold-out accuracy at a fixed threshold of 0.5, and the seed was
fixed at 42 with neither repeated runs nor averaging over seeds.

The three models were implemented with scikit-learn (random forest), xgboost
(XGBoost) and \texttt{pytorch\_tabnet} (TabNet) on CPU, with early stopping
and the library default settings for the remaining options
(Table~\ref{tab:snuhmodels}).

\begin{table}[htbp]
\centering
\small
\begin{tabular}{@{}lp{8.4cm}r@{}}
\toprule
Model & Hyperparameters & Cross-validated AUROC \\
\midrule
Random Forest & \texttt{n\_estimators=300, max\_depth=20,} \newline
\texttt{min\_samples\_leaf=2} & 0.9689 \\
XGBoost & \texttt{n\_estimators=200, max\_depth=6,} \newline
\texttt{learning\_rate=0.1} & 0.9728 \\
TabNet & \texttt{n\_d=32, n\_a=16, n\_steps=4,} \newline
\texttt{gamma=1.3, max\_epochs=100,} \newline
\texttt{batch\_size=256} & 0.9632 \\
\bottomrule
\end{tabular}
\caption{The three pre-trained SNUH models and the retained hyperparameters.
The cross-validated AUROC is the mean of the 5-fold stratified cross-validation
performed inside the SNUH training block. The hold-out AUROC of the retained
models is given in Table~\ref{tab:transfer}.}
\label{tab:snuhmodels}
\end{table}

The weights of the three models were frozen for use in the subsequent
experiments and were not re-trained on the MGH data.

\subsection{MGH cohort construction}
\label{sec:mgh}

The MGH source data were extracted as the cases labeled with hypoxemia from
the monitoring data recorded in the intensive care unit and in the operating
room between 2025-01-01 and 2025-12-31, and were provided as a negative file
and a positive file, both containing the patient identifier (CSN). The
negative file comprised 45,257 events (45,257 patients, one event per patient)
and the positive file 20,153 events (11,520 patients, the same patient
contributing several cases, at most 72 events per patient). The patients of the
two files together comprise 45,302 (45,257 $+$ 11,520 $-$ 11,475 patients
appearing in both files), of whom 26,610 (58.7\,\% of the source) were used
in the final analysis. The events were distributed evenly over the 12 months,
with 4,843--5,904 events per month (65,410 events in total), and therefore
represent the records of the whole year, restricted to neither a particular
period nor a particular ward. The output schema, that is, the column names
and their order, was copied from the SNUH data so that the schemas of the two
datasets are identical. The slot mapping is one to one and preserves the
order, and no unit conversion is applied. The unit consistency was verified
by checking whether the 5th--95th percentiles of each signal at MGH overlap
the SNUH reference range, and whether the implied respiratory rate, obtained
as the minute ventilation divided by the tidal volume, falls within the
physiological range of 10--40 breaths per minute.

All events of the two
source files were pooled, so that the only events removed were the
down-sampled events of the balancing procedure. From the 45,257 negative events,
20,153 were drawn at random (seed 42, without replacement), and all 20,153
positive events were retained, which gave a balanced pool of 40,306 events
$\times$ 181 columns (positivity 0.500).

The balanced pool contains 26,610 patients, of whom 20,153 contribute
negative events, 11,520 contribute positive events and 5,063 contribute both a
negative and a positive event. Since the negative events number one per patient,
no patient is duplicated on the negative side, whereas several cases of the
same patient are retained on the positive side. A split at event level could
therefore include the same patient in both the training and the evaluation
data, so the split has to be performed at patient level.

The unique patient list was permuted with seed 42, and whole patients were
moved to the evaluation set until the accumulated number of events reached the
target value ($40{,}306 \times 0.2 = 8{,}061$ events), the remaining patients
being assigned to the training pool (Table~\ref{tab:cohorts}). The patient
overlap between the training pool and the evaluation set is 0.

\begin{table}[htbp]
\centering
\small
\begin{tabular}{@{}lrrrrr@{}}
\toprule
Stage & Events & Negative & Positive & Positivity & Patients \\
\midrule
Original negative & 45,257 & 45,257 & -- & -- & 45,257 \\
Original positive & 20,153 & -- & 20,153 & -- & 11,520 \\
Original combined (patients de-duplicated) & 65,410 & 45,257 & 20,153 & 0.308 & 45,302 \\
Balanced pool (1:1) & 40,306 & 20,153 & 20,153 & 0.500 & 26,610 \\
Training pool (patient-level 8:2) & 32,245 & 16,172 & 16,073 & 0.4985 & 21,341 \\
Test set (patient-level 8:2) & 8,061 & 3,981 & 4,080 & 0.5061 & 5,269 \\
\bottomrule
\end{tabular}
\caption{Construction of the MGH cohort: the two source files, the 1:1
balanced pool and the patient-level 8:2 split that defines the single fixed
evaluation set.}
\label{tab:cohorts}
\par\smallskip
\parbox{0.94\textwidth}{\footnotesize Note: the 45,302 patients of the combined
source are the union of the two files (45,257 $+$ 11,520 $-$ 11,475 patients
appearing in both files); the number of events is not de-duplicated.}
\end{table}

The evaluation set comprises approximately 8,000 events (8,061 events) and is the
single fixed evaluation set used identically in all experiments. It is the
same for every combination of sample, representation, algorithm and seed, and
it was never used for model selection in the adapter experiments. The
evaluation set consists of the approximately 8,000 events (8,061 events: 4,080
positive, 3,981 negative, 5,269 patients) separated at patient level from the
40,306-event MGH cohort, which is eight times the largest adapter training
sample (1,000 events). The estimate of the adapter performance is therefore not
dependent on the sample-selection error of the training sample, and the
reported AUROC differences have to be interpreted within the range of the
sampling variability of the evaluation set itself.

For all slots of the six MGH signals (1,209,180 slots per signal) the
number of missing values was 0. The distribution of each signal and the
proportion of values outside the physiological range are given in
S2 Table and S3 Table. Most of the out-of-range values were 0, that
is, unrecorded by the sensor, and neither outlier handling nor imputation
was applied.

\subsection{Upper bound as a reference line}

The upper bound is the performance of a model trained on the whole MGH
training pool of 32,245 events, and serves as a reference line for judging how
many local labels the adapter requires. The upper-bound models for random
forest and XGBoost were selected by searching the candidate settings again on
the MGH data: random forest with \texttt{n\_estimators=200,
max\_depth=None, min\_samples\_split=5} reached an AUROC of 0.8870, and
XGBoost with \texttt{n\_estimators=500,\allowbreak\ max\_depth=6,\allowbreak\
learning\_rate=0.05,\allowbreak\ subsample=0.8,\allowbreak\
colsample\_bytree=0.8} reached an AUROC of 0.8972; the best
of the candidate settings reached an AUROC of 0.8828 for TabNet.

The reach of the upper bound was computed as
$\mathrm{adapter\ AUROC}/\mathrm{upper\ bound\ AUROC}\times 100$. Since the
upper-bound settings were selected on the AUROC of the MGH evaluation set,
the upper-bound figures contain an optimistic bias. The adapters use fixed
hyperparameters and are therefore free of this bias, so the reach is
computed conservatively.

\subsection{Local training samples}
\label{sec:samples}

The adapters were trained on samples of $N$ events drawn from the MGH training
pool. $N$ takes five values, 100, 200, 300, 500 and 1,000, and five
independently drawn replicates were obtained for each $N$, giving 25 samples
in total. The range of $N$ was set to observe how
far the curve converges towards the upper bound of the destination cohort
along the learning curve, and not to present the performance at each point as
a clinical recommendation.

The extraction was performed as a patient-level balanced sampling. The
positions of the positive and the negative events of each patient were first
compiled, the list of positive patients was then permuted with a seed and one
event per patient was selected until $N/2$ events had been obtained, and in the
list of negative patients the patients already selected were skipped while
the remaining $N/2$ events were selected. All 25 samples were exactly 1:1
balanced, no patient was repeated within a sample, and the overlap with the
patients of the evaluation set was 0.

\subsection{Input representations}
\label{sec:reps}

The three frozen SNUH models are used in two ways. The first is as the
baseline of the transfer performance, and the second is as a feature
generator. The feature generator produces predicted probabilities, not
embeddings and not SHAP values.

The eight pre-trained summary features consist of the positive-class
probabilities obtained by passing the 180 raw slots of the MGH events through
the three frozen SNUH models, together with their summary statistics
(Table~\ref{tab:pretrained}). The derived block of 89 features consists of 78
per-signal trajectory statistics (6 signals $\times$ 13 statistics), 6
ventilation indices and 5 threshold durations (Table~\ref{tab:derived}). The 13
statistics are defined in Table~\ref{tab:stats}, and the complete definitions
of the pre-trained and derived features are given in S1 Table.

\begin{table}[htbp]
\centering
\small
\begin{tabular}{@{}ll@{}}
\toprule
Feature & Definition \\
\midrule
\texttt{p\_RF} & Positive-class probability of the frozen SNUH random forest \\
\texttt{p\_XGB} & Positive-class probability of the frozen SNUH XGBoost model \\
\texttt{p\_TabNet} & Positive-class probability of the frozen SNUH TabNet \\
\texttt{p\_mean} & Mean of the three probabilities \\
\texttt{p\_std} & Population standard deviation (ddof $=0$) of the three probabilities \\
\texttt{p\_max} & Maximum of the three probabilities \\
\texttt{p\_min} & Minimum of the three probabilities \\
\texttt{p\_range} & \texttt{p\_max} $-$ \texttt{p\_min} \\
\bottomrule
\end{tabular}
\caption{The eight pre-trained summary features. They are always computed from
the 180 raw slots, independently of the representation they are attached to.}
\label{tab:pretrained}
\end{table}

\begin{table}[htbp]
\centering
\small
\begin{tabular}{@{}llp{10.4cm}@{}}
\toprule
Block & Size & Content \\
\midrule
Per-signal statistics & 78 & 6 signals $\times$ 13 statistics (Table~\ref{tab:stats}) \\
Ventilation ratios & 6 & Oxygenation ratio (mean and worst case), minute ventilation per inspired oxygen fraction, tidal volume per minute ventilation, expired carbon dioxide per minute ventilation, ventilation efficiency \\
Threshold durations & 5 & Fraction of the window with SpO$_2<95$, EtCO$_2<25$, FiO$_2>50$, TV $<100$, MV $<2$ \\
\bottomrule
\end{tabular}
\caption{Composition of the 89-dimensional derived block. All ratios add
$10^{-6}$ to their denominator to avoid division by zero, and all threshold
features are the fraction of the 30 slots violating the condition.}
\label{tab:derived}
\end{table}

\begin{table}[htbp]
\centering
\small
\begin{tabular}{@{}ll@{}}
\toprule
Statistic & Definition on the 30-slot trajectory $x$ \\
\midrule
\texttt{min}, \texttt{max} & $\min(x)$, $\max(x)$ \\
\texttt{mean}, \texttt{median} & $\mathrm{mean}(x)$, $\mathrm{median}(x)$ \\
\texttt{q25}, \texttt{q75} & 25th and 75th percentiles of $x$ \\
\texttt{std} & Population standard deviation of $x$ (ddof $=0$) \\
\texttt{range} & $\max(x)-\min(x)$ \\
\texttt{slope} & $x_{29}-x_{0}$, the total change across the window \\
\texttt{accel} & $(x_{29}-x_{15})-(x_{15}-x_{0})$, the second difference \\
\texttt{early\_mean}, \texttt{late\_mean} & Mean of $x_{0:15}$ and of $x_{15:30}$ \\
\texttt{change} & \texttt{late\_mean} $-$ \texttt{early\_mean} \\
\bottomrule
\end{tabular}
\caption{The 13 per-signal statistics. They are computed for each of the six
signals in the order SpO$_2$, EtCO$_2$, FiO$_2$, TV, PIP, MV, giving 78
features in total.}
\label{tab:stats}
\end{table}

The three input representations compared in the main text are the 180 raw
slots, the 180 raw slots plus the eight pre-trained features (188), and the
89 derived features plus the same eight pre-trained features (97). The derived features were computed in 64-bit
floating point, the infinities were replaced by missing values and then by
zeros, and the values were converted to 32-bit floating point. No
demographic variable is included in any of the representations. The derived
block on its own (89 dimensions), without the pre-trained summary, was also
computed but lies outside the comparison made in the main text.

\subsection{Adapters}
\label{sec:adapters}

The adapters are classifiers trained on the MGH local labels, and two were
used, random forest and XGBoost. The hyperparameters were not tuned per $N$,
per representation and per cohort; identical fixed values were used in all
conditions: random forest with \texttt{n\_estimators=300, max\_depth=8,
min\_samples\_leaf=3}, and XGBoost with \texttt{n\_estimators=200,
max\_depth=4, learning\_rate=0.05, subsample=0.8,
colsample\_bytree=0.8}.

No early stopping was applied to the adapters, and the results of each
condition were computed with five model seeds. The aggregation was performed
in two stages. Within each combination of sample, representation and
algorithm, the results over the five seeds were averaged, and the mean and
the standard deviation over the five replicate samples were then computed. The total number of raw measurements is 25 samples
$\times$ 3 representations $\times$ 2 algorithms $\times$ 5 seeds $=$ 750.

A separate control experiment was performed to check whether the fixed
hyperparameters had lowered the performance. Ten of the eleven candidates,
namely the fixed value together with the ten candidates of the pre-training
stage, were evaluated in each condition, and the setting was selected by a
5-fold stratified cross-validation within the $N$-event sample. In total, 300 settings ($=$ 5
$N$ $\times$ 3 representations $\times$ 2 adapters $\times$ 10 settings) were evaluated.

\subsection{Calibration and threshold analysis}
\label{sec:calibration}

Three models were analyzed: the frozen SNUH random forest applied to the MGH
evaluation set (the transfer baseline), the final adapter ($N=1000$,
derived-plus-pre-trained, 97 dimensions, random forest) and the reference line
trained on all 32,245 MGH events. For the adapter the analysis was run separately
for each of the five replicate training sets and summarized as mean $\pm$ SD.

Three calibration measures were used: the expected calibration error (ECE) over
ten equal-width bins, the Brier score and the log loss. We further report the
calibration intercept and slope obtained from a logistic regression of the label
on $\operatorname{logit}(p)$, so that perfect calibration corresponds to an intercept of 0
and a slope of 1. Threshold characteristics are summarized at the threshold that
maximizes the Youden index ($J=$ sensitivity $+$ specificity $-1$), reporting the
sensitivity, the specificity, the predictive values and the number of alarms per
1,000 windows, and additionally at the thresholds that reach a sensitivity and a
specificity of 90 \%.

Because the evaluation set was balanced to a positive rate of 50.6 \%, its
predictive values are far higher than in unselected clinical data. We therefore
also report how the same operating point (sensitivity and specificity held
fixed) translates into an assumed prevalence of 1 \% and 2 \%. The calibration
curves are given in S6 Table.

\subsection{Outcome measures and statistical analysis}

All performance was computed on the fixed evaluation set of 8,061 events. The
measures of discriminative performance are the AUROC and the AUPRC, the AUPRC
being computed as the average precision and not as a trapezoidal
approximation. Accuracy, sensitivity, specificity, F1, the Brier score,
calibration and threshold-based measures were not computed for every cell.
Separately from discrimination, we asked whether the probabilities can be read
as risks and at which threshold an alarm system would operate
(Section~\ref{sec:calibration}).

The point estimate of each condition is the mean over the five replicates,
and the uncertainty is reported as the standard deviation between the
replicates together with the minimum--maximum range. The contrasts between
representations are reported as the mean difference over the five values of
$N$ ($\Delta$AUROC), together with the minimum--maximum range and the number
of values of $N$ (out of five) at which the second representation was
superior. Superiority at all five points was used as a consistency
indicator, and this is not a hypothesis test.

The present study performed no test of statistical significance and reports
no $p$ values, for three reasons. First, normality cannot be assumed with
five replicates. Second, the reporting unit is only the five values of $N$.
Third, because of the two-stage aggregation, that is, the averaging over the
seeds followed by the averaging over the replicates, the observations are not
independent of each other. In this design it was judged more appropriate to
report the point estimate, the standard deviation and the consistency
together.

The sample size was not computed formally. The range of $N$ was set from 100
to 1,000 so as to cover the region in which the performance saturates in
small samples. The reach of the upper bound is therefore an estimate on a
statistically thin sample, and the five replicates are a device to mitigate
this limitation.

\section{Results}
\label{sec:results}

\subsection{Transfer performance of the frozen models}
\label{sec:shift}

Applied to the MGH evaluation set without any retraining, the frozen models
showed a marked decrease in AUROC when transferred from the SNUH hold-out set
to MGH (Table~\ref{tab:transfer}).

\begin{table}[htbp]
\centering
\caption{Transfer performance of the frozen models. The models were applied to
the 8,061-event MGH evaluation set without any retraining.}
\label{tab:transfer}
\small
\begin{tabular}{@{}lrrrr@{}}
\toprule
Model & SNUH hold-out AUROC & MGH test AUROC & MGH test AUPRC & AUROC drop \\
\midrule
Random Forest & 0.9702 & 0.7623 & 0.7092 & $-0.2079$ \\
XGBoost & 0.9706 & 0.7796 & 0.7714 & $-0.1910$ \\
TabNet (reference) & 0.9628 & 0.7199 & 0.7453 & $-0.2429$ \\
\bottomrule
\end{tabular}
\end{table}

The AUROC of the random forest fell from 0.9702 to 0.7623, a decrease of 0.2079,
and the AUROC of XGBoost from 0.9706 to 0.7796, a decrease of 0.1910; the
corresponding AUPRC values were 0.7092 and 0.7714. TabNet gave the lowest
transfer performance (0.7199) and the largest loss ($-0.2429$). The principal
comparisons of the manuscript are therefore restricted to the single models,
the random forest and XGBoost.

\subsection{The full local training set as a reference}
\label{sec:upper}

The upper bound obtained by retraining on all 32,245 events of the MGH training
pool was 0.8870 for the random forest, 0.8972 for XGBoost and 0.8828 for
TabNet, and thus did not reach the performance on the SNUH hold-out set. Since
the two cohorts differ in their patient population and in their hypoxemia
labeling protocol, the lower destination baseline that appears even with full
training is understood as a property of the difference between the cohorts.

Once this reference is fixed, the size of the difference between the frozen
transfer performance (0.7623, 0.7796) and the performance of full local
training (0.8870, 0.8972) can be compared on a common scale, together with the
extent to which local labels can close that difference. This has to be read
together with the adapter results of the following section.

\subsection{Adapter performance}
\label{sec:adapter}

\begin{figure}[htbp]
\centering
\includegraphics[width=\textwidth]{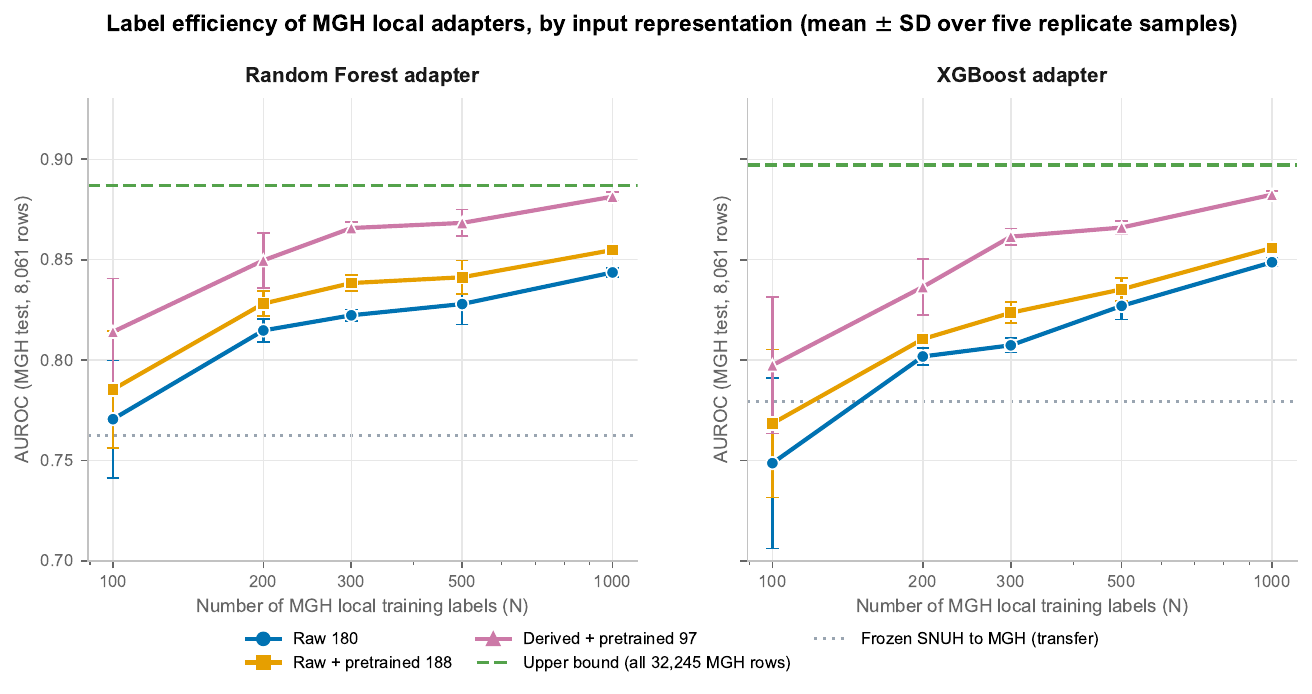}
\caption{Adapter AUROC as a function of the number of MGH local labels, for
three input representations (mean $\pm$ SD over five replicate samples). The
green dashed line is the upper bound (trained on all 32,245 MGH events) and the
grey dotted line is the frozen transfer baseline.}
\label{fig:adapter}
\end{figure}

The performance of the adapter trained on $N$ local MGH labels was measured on
the fixed evaluation set (Table~\ref{tab:adapter}, Fig~\ref{fig:adapter}).
All values are the mean $\pm$ standard deviation computed from five replicate
samples of five seeds each.

\begin{table}[htbp]
\centering
\caption{Adapter performance at $N=300$ on the fixed MGH evaluation set.}
\label{tab:adapter}
\small
\resizebox{\textwidth}{!}{%
\begin{tabular}{@{}lrrrr@{}}
\toprule
Representation & Random forest AUROC & Random forest AUPRC & XGBoost AUROC & XGBoost AUPRC \\
\midrule
raw 180 & $0.8223 \pm 0.0029$ & $0.8378 \pm 0.0056$ & $0.8074 \pm 0.0036$ & $0.8227 \pm 0.0070$ \\
raw + pretrained 188 & $0.8384 \pm 0.0041$ & $0.8503 \pm 0.0078$ & $0.8236 \pm 0.0052$ & $0.8314 \pm 0.0090$ \\
derived + pretrained 97 & $0.8658 \pm 0.0029$ & $0.8784 \pm 0.0051$ & $0.8615 \pm 0.0041$ & $0.8745 \pm 0.0058$ \\
\bottomrule
\end{tabular}%
}
\end{table}

For the comparison between algorithms the values at $N=300$ are given in the
table; the full range over $N$ is shown in Fig~\ref{fig:adapter}.

\subsection{Reach of the reference}
\label{sec:reach}

\begin{figure}[htbp]
\centering
\includegraphics[width=\textwidth]{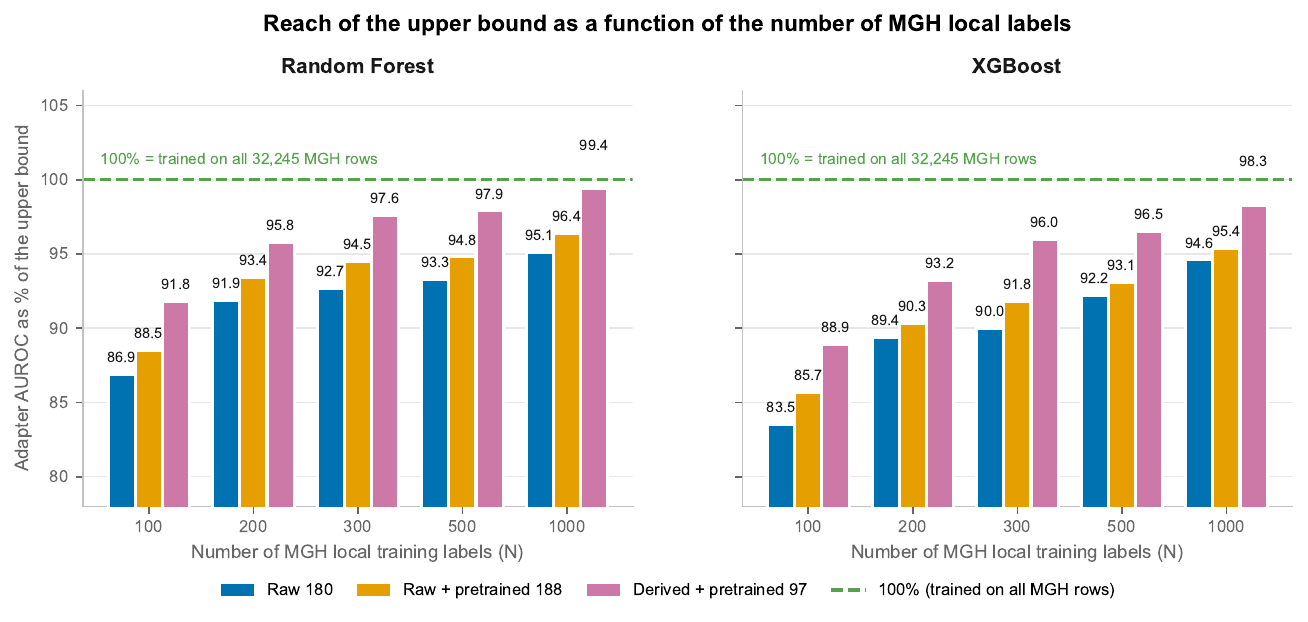}
\caption{Adapter AUROC as a percentage of the upper bound. At $N=1000$ the
derived-plus-pre-trained representation reaches 99.4\,\% (random forest) and
98.3\,\% (gradient boosting) of the performance obtained from all 32,245 MGH
training events.}
\label{fig:reach}
\end{figure}

The reach of the adapter relative to the reference increased as $N$ grew
(Table~\ref{tab:reach}, Fig~\ref{fig:reach}).

\footnotesize
\setlength{\tabcolsep}{3pt}
\begin{longtable}{@{}>{\raggedright\arraybackslash}p{0.80cm}>{\raggedright\arraybackslash}p{2.30cm}>{\raggedright\arraybackslash}p{3.10cm}>{\raggedright\arraybackslash}p{1.70cm}>{\raggedright\arraybackslash}p{1.60cm}>{\raggedright\arraybackslash}p{1.60cm}>{\raggedright\arraybackslash}p{1.60cm}>{\raggedright\arraybackslash}p{1.60cm}@{}}
\caption{Reach of the upper bound: adapter AUROC expressed as a percentage of the AUROC of the model trained on all 32,245 MGH training events. (a) Derived + pretrained 97, (b) Raw + pretrained 188, (c) Raw 180}\label{tab:reach}\\
\toprule
N & Algorithm & Representation & Dimension & Adapter AUROC & Adapter AUROC SD & Upper-bound AUROC & Reach of upper bound (\%) \\
\midrule
\endfirsthead
\multicolumn{8}{c}{\tablename\ \thetable{} (continued)} \\
\toprule
N & Algorithm & Representation & Dimension & Adapter AUROC & Adapter AUROC SD & Upper-bound AUROC & Reach of upper bound (\%) \\
\midrule
\endhead
\bottomrule
\endfoot
100 & Random Forest & (a) & 97 & 0.8141 & 0.0265 & 0.8870 & 91.8 \\
100 & Random Forest & (b) & 188 & 0.7854 & 0.0290 & 0.8870 & 88.5 \\
100 & Random Forest & (c) & 180 & 0.7706 & 0.0293 & 0.8870 & 86.9 \\
200 & Random Forest & (a) & 97 & 0.8497 & 0.0137 & 0.8870 & 95.8 \\
200 & Random Forest & (b) & 188 & 0.8281 & 0.0062 & 0.8870 & 93.4 \\
200 & Random Forest & (c) & 180 & 0.8148 & 0.0057 & 0.8870 & 91.9 \\
300 & Random Forest & (a) & 97 & 0.8658 & 0.0029 & 0.8870 & 97.6 \\
300 & Random Forest & (b) & 188 & 0.8384 & 0.0041 & 0.8870 & 94.5 \\
300 & Random Forest & (c) & 180 & 0.8223 & 0.0029 & 0.8870 & 92.7 \\
500 & Random Forest & (a) & 97 & 0.8683 & 0.0067 & 0.8870 & 97.9 \\
500 & Random Forest & (b) & 188 & 0.8413 & 0.0083 & 0.8870 & 94.8 \\
500 & Random Forest & (c) & 180 & 0.8279 & 0.0103 & 0.8870 & 93.3 \\
1,000 & Random Forest & (a) & 97 & 0.8814 & 0.0022 & 0.8870 & 99.4 \\
1,000 & Random Forest & (b) & 188 & 0.8548 & 0.0016 & 0.8870 & 96.4 \\
1,000 & Random Forest & (c) & 180 & 0.8437 & 0.0022 & 0.8870 & 95.1 \\
100 & XGBoost & (a) & 97 & 0.7975 & 0.0339 & 0.8972 & 88.9 \\
100 & XGBoost & (b) & 188 & 0.7685 & 0.0368 & 0.8972 & 85.7 \\
100 & XGBoost & (c) & 180 & 0.7487 & 0.0425 & 0.8972 & 83.5 \\
200 & XGBoost & (a) & 97 & 0.8364 & 0.0139 & 0.8972 & 93.2 \\
200 & XGBoost & (b) & 188 & 0.8105 & 0.0029 & 0.8972 & 90.3 \\
200 & XGBoost & (c) & 180 & 0.8018 & 0.0043 & 0.8972 & 89.4 \\
300 & XGBoost & (a) & 97 & 0.8615 & 0.0041 & 0.8972 & 96.0 \\
300 & XGBoost & (b) & 188 & 0.8236 & 0.0052 & 0.8972 & 91.8 \\
300 & XGBoost & (c) & 180 & 0.8074 & 0.0036 & 0.8972 & 90.0 \\
500 & XGBoost & (a) & 97 & 0.8660 & 0.0034 & 0.8972 & 96.5 \\
500 & XGBoost & (b) & 188 & 0.8352 & 0.0057 & 0.8972 & 93.1 \\
500 & XGBoost & (c) & 180 & 0.8270 & 0.0067 & 0.8972 & 92.2 \\
1,000 & XGBoost & (a) & 97 & 0.8824 & 0.0019 & 0.8972 & 98.3 \\
1,000 & XGBoost & (b) & 188 & 0.8558 & 0.0011 & 0.8972 & 95.4 \\
1,000 & XGBoost & (c) & 180 & 0.8487 & 0.0021 & 0.8972 & 94.6 \\
\end{longtable}
\normalsize
\setlength{\tabcolsep}{5pt}

At $N=1{,}000$ the derived-plus-pre-trained adapter reached an AUROC of 0.8814
(random forest) and 0.8824 (XGBoost), that is 99.4\,\% (random forest) and
98.3\,\% (XGBoost) of the reference, whereas at the same $N$ the
raw representation was 4--6 percentage points lower. At $N=300$ the reach of
the derived-plus-pre-trained representation was 97.6\,\% and 96.0\,\%. The
reach patterns of the random forest and of XGBoost were broadly the same. In
other words, the level of the several thousand to several tens of thousands of
events that are actually used in training can be replaced by 1,000 events, and the
reach curve almost converges to the reference around $N=300$.

\subsection{Representation contrasts}
\label{sec:contrasts}

Averaging the AUROC difference between the input representations over the five
points of $N$, the second representation was superior at all five points in
all three contrasts (Table~\ref{tab:contrasts}).

\begin{table}[htbp]
\centering
\caption{Pairwise contrasts between representations, averaged over the five training-set sizes.}
\label{tab:contrasts}
\small
\resizebox{\textwidth}{!}{%
\begin{tabular}{@{}llrrr@{}}
\toprule
Algorithm & Contrast & Delta AUROC mean & Delta AUROC min & Delta AUROC max \\
\midrule
Random Forest & Raw 180 -> Raw + pretrained 188 & 0.0137 & 0.0112 & 0.0160 \\
Random Forest & Raw 180 -> Derived + pretrained 97 & 0.0400 & 0.0349 & 0.0435 \\
Random Forest & Raw + pretrained 188 -> Derived + pretrained 97 & 0.0262 & 0.0215 & 0.0287 \\
XGBoost & Raw 180 -> Raw + pretrained 188 & 0.0120 & 0.0071 & 0.0198 \\
XGBoost & Raw 180 -> Derived + pretrained 97 & 0.0420 & 0.0336 & 0.0541 \\
XGBoost & Raw + pretrained 188 -> Derived + pretrained 97 & 0.0300 & 0.0260 & 0.0379 \\
\bottomrule
\end{tabular}
}
\end{table}

Adding the eight pre-trained summary features to the raw representation alone
raised the AUROC by 0.0137 on average (random forest) and by 0.0120 (XGBoost).
Changing the representation from the raw one to the derived-plus-pre-trained
one raised it by 0.0400 and by 0.0420. The minimum was positive in all three
contrasts, so that there was no reversal at any point of $N$. In other words,
even in a destination cohort that differs from the source in both institution
and patient population, the predictions of the frozen SNUH model carried more
information than a model built from the raw signals alone.

Comparing the effect sizes of the two axes, for the random forest with the
derived-plus-pre-trained representation the gain from increasing $N$ from 100
to 1,000 was $+0.0673$ (0.8141 $\rightarrow$ 0.8814), whereas the gain from
changing the representation from the raw one to the derived-plus-pre-trained
one within the same algorithm was $+0.0400$ on average over the whole range
of $N$.

\subsection{Variability across replicate training sets}
\label{sec:variability}

When five replicates were drawn independently and retrained under identical
conditions, the variability was larger the smaller $N$ was
(Table~\ref{tab:variabilitysummary}).

\begin{table}[htbp]
\centering
\caption{Variability across replicates (random forest, derived + pretrained
97) on the fixed MGH evaluation set.}
\label{tab:variabilitysummary}
\small
\begin{tabular}{@{}lrrr@{}}
\toprule
N & AUROC mean & min--max & AUPRC mean \\
\midrule
100 & 0.8141 & 0.7736--0.8418 & 0.7910 \\
200 & 0.8497 & 0.8256--0.8654 & 0.8551 \\
300 & 0.8658 & 0.8629--0.8711 & 0.8784 \\
500 & 0.8683 & 0.8609--0.8785 & 0.8828 \\
1,000 & 0.8814 & 0.8775--0.8841 & 0.8999 \\
\bottomrule
\end{tabular}
\end{table}

The standard deviation decreased by a factor of about 12, from 0.0265 at
$N=100$ to 0.0022 at $N=1{,}000$. The starting point of the learning curve,
$N=100$, is therefore a point at which the result depends strongly on the draw
of the training sample, and the estimate stabilises as $N$ grows. At $N=100$
the individual AUROC values of the five replicates were 0.8418, 0.8337, 0.7919,
0.8294 and 0.7736. The minimum was 0.011 above the frozen transfer performance
(0.7623), and the maximum was of the same order as the mean at $N=300$
(0.8658). The values of this range are intended to read the shape of the
curve and do not recommend the performance attained at any particular $N$.

\subsection{Calibration and threshold analysis}
\label{sec:calibration-results}

The three models differed markedly in how well their probabilities were
calibrated. The frozen SNUH random forest ranked
the patients adequately (AUROC 0.7623) but was poorly calibrated: its ECE was
0.1759 and its mean predicted probability, 0.332, was far below the observed
event rate of 0.506. In the 0.2--0.3 bin the observed event rate was 0.52 and in
the 0.4--0.5 bin it was 0.71, so the model under-stated the risk in the middle
of its range.

The adapter was calibrated. Its ECE was $0.0418\pm0.0038$ and its mean
predicted probability, $0.514\pm0.003$, matched the observed event rate of
0.506; the calibration intercept was $-0.047\pm0.029$. Compared with the ECE of
0.0271 and the intercept of 0.068 of the reference line trained on all 32,245
events, the adapter was therefore almost as well calibrated as a model trained on
the whole destination cohort. Its calibration slope of $1.265\pm0.067$ was above
1, indicating a mild tendency to over-predict at the extremes (observed event
rate 0.998 in the 0.9--1.0 bin and 0.179 in the 0.2--0.3 bin).

The threshold characteristics of the adapter and of the reference line were
similar. The Youden-optimal threshold was
$0.537\pm0.038$ for the adapter and 0.511 for the reference line, giving a
sensitivity of $0.779\pm0.040$ and a specificity of $0.816\pm0.037$, with
$485\pm38$ alarms per 1,000 windows (of which $91\pm18$ were false). The frozen
model needed a threshold of 0.223 to reach a sensitivity of 0.837 at a
specificity of 0.602, that is 620 alarms per 1,000 windows.

These numbers must not, however, be transferred to clinical use as they stand.
Because the evaluation set has a positive rate of 50.6 \%, the predictive
values are far higher than they would be in
practice. At an assumed prevalence of 2 \% the
same operating point detects about 16 of 20 events per 1,000 windows and raises
196 alarms, of which only 8.2 \% are true events; at 1 \% it raises 190 alarms
of which 4.2 \% are true events. A gap therefore remains between the ranking
performance of the model (AUROC 0.88) and an absolute risk estimate that could
be acted on, and the operating threshold has to be chosen in a separate
analysis and in negotiation with the clinical setting.

\section{Discussion}
\label{sec:discussion}

Transferring an intraoperative hypoxemia prediction model from the SNUH
pediatric surgical cohort to the mixed adult intensive-care and operating-room
cohort of MGH reduced the AUROC of the frozen random forest from 0.9702 to
0.7623 and that of XGBoost from 0.9706 to 0.7796 (Table~\ref{tab:transfer}).
The destination cohort itself supports a lower ceiling than the source cohort:
a model trained on all 32,245 MGH events reached 0.8870 and 0.8972, because
the patient population and the labeling convention differ and because the
MGH 60-second window does not contain the nadir of the event. A model trained
on only 1,000 local labels with the derived-plus-pre-trained representation
reached 0.8814 (random forest) and 0.8824 (XGBoost), that is 99.4\,\% and
98.3\,\% of that reference line, and was calibrated on the destination cohort
(ECE 0.042 against 0.176 for the frozen model). Most of the loss caused by
transferring the weights unchanged is therefore recoverable with a small
number of local labels.

The two factors examined here act on independent axes. At a fixed label count,
changing the raw representation to the derived-plus-pre-trained one gained
$+0.0400$ AUROC for the random forest and $+0.0420$ for XGBoost, ahead at all
five label counts, and adding the frozen predictions to the raw signals alone
gained $+0.0137$ and $+0.0120$. A few hundred labels already approach the
reference line (97.6\,\% and 96.0\,\% at $N=300$), whereas the variability
across replicate training sets is largest at $N=100$ (SD 0.0265) and falls
about twelvefold by $N=1{,}000$. An adoption plan should therefore budget for
the local label set and for the input representation as separate items, and
should evaluate the model against the reference line that the destination
data support rather than against its internal-validation score.

Baek and colleagues reported external degradation on the same SNUH cohort,
with XGBoost falling from an internal AUROC of 0.855 to 0.786
\cite{Baek2026,Baek2026Corr}; the transfer results obtained here agree in
direction and magnitude. Their question was which architecture transfers
best, whereas this study asks what should be done when the destination has
only a handful of local labels. The instability of external AUROC (prediction
interval at least $\pm0.1$ \cite{vanLeeuwen2025}) and the biases of
calibration across hospitals \cite{VanCalster2019,Liou2024} also caution
against reading small differences as fixed properties of a model.

For an institution that intends to adopt a model trained elsewhere, the
practical procedure suggested by these results is to begin with the frozen
model as the baseline, to use the derived-plus-pre-trained representation
from the start, to read from the learning curve the point at which the
marginal value of an additional label becomes small, and to choose the alarm
threshold separately in the clinical setting. Because the evaluation set was
balanced to a positive rate of 50.6\,\%, the operating point that gives
sensitivity 0.78 and specificity 0.82 at the Youden threshold would raise 196
alarms per 1,000 windows at a prevalence of 2\,\%, of which only 8.2\,\% would
be true events. A good ranking performance does not remove the need to choose
the alarm tolerance together with the clinical setting.

\section{Conclusion}
\label{sec:conclusion}

An intraoperative hypoxemia prediction model trained at one institution and on one patient population lost a substantial part of its discrimination when transferred to a cohort that differed in both institution and patient population. Most of this loss was recovered with a small number of local labels. With the derived-plus-pre-trained representation, both the random forest and XGBoost models came close to the performance of the reference model trained on the full destination cohort. The adapted model was also well calibrated on the destination cohort, and its calibration was much better than that of the frozen model.
The design of the input representation was an independent factor. It improved AUROC at a fixed label count, separately from the effect of adding local labels.
These results indicate that a model trained at another institution can be reused at a destination institution through a small local label set and a destination-specific input representation.


\section*{Acknowledgments}
To be completed before submission.

\section*{Author Contributions}
To be completed with the CRediT taxonomy before submission
(Conceptualization, Data curation, Formal analysis, Funding acquisition,
Investigation, Methodology, Project administration, Resources, Software,
Supervision, Validation, Visualization, Writing -- original draft, Writing --
review and editing).

\section*{Funding}
This research was supported by a grant of the Korea Health Technology R\&D Project through the Korea Health Industry Development Institute (KHIDI), funded by the Ministry of Health \& Welfare, Republic of Korea (grant number: RS-2024-00439677, NTIS number:2460003917).

\section*{Competing Interests}
The authors have declared that no competing interests exist.

\section*{Ethics Approval and Consent to Participate}
Both cohorts are de-identified retrospective data obtained under the
institutional review board approval of the respective institution, with the
requirement for individual consent for the collection and use of personal data
waived. The SNUH cohort is an open dataset
(\url{https://maic.or.kr/challenge/21/info/overview}), and the MGH cohort was
provided under institutional review board approval (IRB\# 2026P001821). The two
institutions did not share data with each other, so no data use agreement was
required. The present analyses were performed on the de-identified derived
datasets only.

\section*{Consent for Publication}
Not applicable.

\section*{Availability of Code}
All scripts that produce the results, tables and figures of this manuscript are
archived with the analysis artefacts and are available from the corresponding
author on reasonable request; the repository address is to be inserted here
before submission.


\end{document}